\pdfoutput=1
\documentclass[11pt]{article}

\usepackage[preprint]{acl}

\usepackage{times}
\usepackage{latexsym}

\usepackage[T1]{fontenc}

\usepackage[utf8]{inputenc}

\usepackage{microtype}

\usepackage{inconsolata}

\usepackage{graphicx}
\usepackage{booktabs}
\usepackage{multirow}
\usepackage{tcolorbox}
\usepackage{amsmath}

\usepackage{tikz}
\usetikzlibrary{positioning,arrows.meta,backgrounds,fit,calc}
\usepackage{xcolor}

\definecolor{matchblue}{RGB}{200,222,245}
\definecolor{draftred}{RGB}{250,214,214}
\definecolor{draftgreen}{RGB}{209,240,214}

\title{Prompt-Based Speculative Decoding for Grammatical Error Correction}

\author{Ryszard Staruch \\
  Adam Mickiewicz University \\
  \texttt{ryszard.staruch@amu.edu.pl} \\\And
  Filip Graliński \\
  Adam Mickiewicz University \\
  \texttt{filip.gralinski@amu.edu.pl} \\}

\begin{document}
\maketitle

\begin{abstract}
Speculative decoding accelerates LLM inference by drafting tokens that
the target model verifies in parallel, making the output exactly the same as with standard decoding.
Grammatical error correction (GEC) is a natural fit -- the output largely
reuses spans of the input, so drafts can be taken from the prompt itself.
Prior work on prompt-based speculation for GEC, most notably aggressive
decoding (AD), targets seq2seq models evaluated only at batch size~1.
We present the first systematic study of prompt-based speculative
decoding for GEC with decoder-only LLMs under batched serving, covering
aggressive decoding and n-gram drafting across English, German and
Ukrainian document-level datasets and batch sizes up to 128. Prompt-based
drafting reaches a 12.24$\times$ speedup at batch size 1, whereas a
draft-model baseline is slower than autoregressive decoding in 53 of 60
configurations. We further introduce PAN-SD, a position-aware variant of
n-gram drafting that breaks ties among equally long matches by alignment
with the source rather than earliest occurrence. It improves the
acceptance rate in all configurations and throughput in most, at no
additional cost. We release our code, data and models.
\end{abstract}

\section{Introduction}
Large Language Models (LLMs) achieve state-of-the-art performance across
a wide range of Natural Language Processing (NLP) tasks, but their size
makes them costly to deploy in terms of hardware, compute and inference
latency. Speculative decoding (SD) reduces this latency by proposing
draft tokens that the target model verifies in a single forward pass, and
is lossless -- rejected drafts are discarded, so the output is identical
to that of autoregressive decoding. 

SD methods differ in how drafts are
obtained. Draft-model-based methods use a separate, smaller neural language model,
whereas prompt-based methods take drafts directly from the input --
n-gram speculative decoding searches the prompt for the longest n-gram
matching the recently generated tokens and drafts the tokens that follow
it \cite{saxena2023promptlookup}.

Recent work has shown that the benefit of SD is fragile, diminishing as
serving batch size grows, and that n-gram speculative decoding is highly
effective for code editing precisely because most of the output is copied
from the input \cite{liu2026speculativedecodingperformanceillusion}.
Grammatical error correction (GEC) is an extreme case of this pattern --
almost the entire output is present in the source text, and the two
differ only at erroneous spans.

\citet{sun-etal-2021-instantaneous} exploited this property in aggressive
decoding (AD), which assumes the output equals the source and decodes it in
parallel, falling back to autoregressive decoding after a divergence
until the generated suffix is again a unique substring of the source. It
was, however, evaluated as a research prototype for a seq2seq model at
batch size~1 on sentence-level data. The effectiveness of prompt-based SD for decoder-only LLMs under practical GEC deployment conditions -- larger batch sizes and document-level inputs -- remains unexplored. In this paper, we address this gap.

We also observe a limitation in n-gram speculative decoding
itself: when several matching n-grams of maximal length exist, it selects
the first occurrence, which for frequent phrases may lie far from the
region currently being corrected. Since GEC output is near-monotonically
aligned with the input, the position of the token being generated
indicates where the correct continuation lies. We therefore introduce
Position-Aware N-gram Speculative Decoding (PAN-SD), which retains the
longest-match criterion but breaks ties by selecting the candidate
closest to the aligned source position, requiring no additional model,
training or forward passes.

Our contributions are as follows:
\begin{itemize}
    \item We conduct the first systematic study of prompt-based SD for
    GEC with decoder-only LLMs under batched serving, covering two
    models, three languages, different configurations and batch sizes up
    to 128.
    \item We introduce PAN-SD, a position-aware variant of n-gram drafting that improves the acceptance rate in every configuration and throughput in most, at no additional cost. Our vLLM implementation makes it immediately usable in production-ready serving deployments.
    \item We show that prompt-based SD pays off most for small batches
    and lightly edited text, which helps decide in advance whether to use
    it and how many tokens to speculate.
    \item We release the source code, data and models for our
    experiments to make them reproducible.\footnote{\url{https://github.com/richardxoldman/gec-speculative-decoding}}
\end{itemize}

\section{Related Work}

\subsection{LLMs for GEC}
A number of studies have explored LLMs for GEC. \citet{davis-etal-2024-prompting} analyzed prompting-based GEC, revealing an over-correction tendency, while \citet{omelianchuk-etal-2024-pillars} inspected contemporary LLM-based approaches using LLMs both as correctors and as rankers. \citet{liang-etal-2025-edit} and \citet{staruch-etal-2025-adapting} fine-tuned LLMs for minimal-edit GEC, achieving state-of-the-art performance among single-model systems, and the MultiGEC-2025 shared task showed a single LLM correcting errors across 12 languages \citep{masciolini-etal-2025-multigec}. Together, these works establish LLMs as the go-to solution for high-quality GEC, but their autoregressive decoding and large parameter counts make inference slow and costly -- a bottleneck speculative decoding aims to address.

\subsection{Speculative Decoding}
\citet{stern2018blockwise} introduced the core draft-and-verify idea, using additional prediction heads to guess future tokens. \citet{cai2024medusa} and \citet{li2024eagle} extended this to modern LLMs -- MEDUSA adds decoding heads verified via tree attention, while EAGLE drafts at the feature level, predicting hidden states one step ahead. \citet{leviathan2023fast} and \citet{chen2023accelerating} instead employ a separate, smaller draft model. All of these require additional parameters, and often training, which complicates deployment.

\subsection{Prompt-Based Speculative Decoding}
Rather than training a draft model, one can draft directly from tokens already in the prompt, exploiting the overlap between input and output. \citet{saxena2023promptlookup} and \citet{yang2023inference} introduce this idea, drafting from the earliest prompt occurrence of the current suffix. \citet{he-etal-2024-rest} extend the retrieval source to an external datastore, and \citet{oliaro2025suffixdecodingextremespeculativedecoding} generalize to arbitrary-length matches via a suffix tree. For GEC specifically, \citet{sun-etal-2021-instantaneous} propose aggressive decoding, which drafts only when the generated suffix is a unique substring of the source, making it conservative.

Prompt-based methods differ mainly in how they handle non-unique matches, i.e.\ which occurrence to draft from. \citet{hu-etal-2025-sam} sidestep this by construction, as their suffix automaton exposes only the earliest occurrence. \citet{zhao2024lookahead} rank continuations by frequency, \citet{lee-etal-2025-promtec} verify the top-$k$ matches in parallel as a token tree, and \citet{wang-etal-2025-alignment} expand matches into draft trees with entropy-adaptive verification, sacrificing losslessness. Closest to our work, \citet{somasundaram-etal-2025-pld} rank occurrences using hidden states or attention weights, which requires model internals unavailable in production serving stacks such as vLLM \citep{kwon2023efficientmemorymanagementlarge}. None of these methods exploit position itself as a criterion, despite GEC output being near-monotonically aligned with its input -- the gap PAN-SD addresses.

\subsection{Empirical Studies of Speculative Decoding}
Because SD methods were evaluated under differing conditions, their results were hard to compare, which motivated more systematic evaluation. \citet{xia-etal-2024-unlocking} introduced Spec-Bench, a unified benchmark now used across the field. \citet{yan-etal-2025-decoding} conducted over 350 experiments with draft-model-based SD, finding that speedup depends primarily on draft-model latency rather than draft quality. Most recently, \citet{liu2026speculativedecodingperformanceillusion} evaluated SD on a production-grade serving engine across realistic batch sizes and found substantial gaps between measured and theoretical speedups. No such study exists for GEC -- prior evaluations, most notably of aggressive decoding, remain confined to sentence-level data at batch size~1 \citep{sun-etal-2021-instantaneous}. Whether the same fragility under batched serving holds for GEC, given its extreme input-output overlap, is the gap this paper addresses.

\section{Methods}
\label{sec:prompt-based-sd}

Prompt-based speculative decoding builds on a simple observation -- for input-grounded tasks, much of the output already appears in the input. Instead of a separate draft model, these methods take draft tokens directly from the text available at inference time, requiring no extra parameters, training, or forward passes.

Let $x = (x_1, \dots, x_n)$ be the input sequence, which for GEC contains
the instruction prompt followed by the source text, and let
$o = (o_1, \dots, o_{t-1})$ be the partially corrected output generated so
far. At step $t$, the method looks for the most recently generated tokens
inside a retrieval sequence $s$, which is either the input alone (when the first token is being generated), $s = x$,
or the input and output together, $s = x \Vert o$.
For a suffix length $m$, let $q^{(m)} = (o_{t-m}, \dots, o_{t-1})$ be the
current query suffix, and let
\begin{equation}
    P^{(m)} = \{\, i \le |s| - m : (s_i, \dots, s_{i+m-1}) = q^{(m)} \,\}
\end{equation}
be the set of positions in $s$ where $q^{(m)}$ occurs. The bound
$i \le |s| - m$ ensures that every match is followed by at least one token
and, when $s = x \Vert o$, excludes the trivial match of $q^{(m)}$ with
itself at the end of the output. Once a position $i \in P^{(m)}$ is chosen,
the tokens that follow the match become the draft:
\begin{equation}
    d = (s_{i+m}, \dots, s_{i+m+k-1}),
\end{equation}
where $k$ is the number of speculative tokens; if fewer than $k$ tokens
follow the match, the draft is truncated accordingly. The target model
verifies $d$ in a single forward pass and accepts the longest prefix
matching its own predictions, so the output stays unchanged. If
$P^{(m)} = \emptyset$ for every admissible $m$, the model falls back to
autoregressive decoding for that step.

Two choices separate prompt-based methods: \emph{when} to speculate, set by the condition placed on $P^{(m)}$, and \emph{which} position $i \in P^{(m)}$ to draft from when several match. Aggressive decoding, n-gram speculative decoding, and our proposed PAN-SD are three different answers to these questions.

\begin{figure*}[t]
\centering
\begin{tikzpicture}[
  tok/.style={draw=black!35, rounded corners=1pt, inner xsep=2.5pt,
              inner ysep=2.5pt, font=\footnotesize, anchor=base west},
  hl/.style={rounded corners=1.5pt, draw=none},
  lbl/.style={font=\footnotesize\bfseries, anchor=base east},
  ann/.style={font=\scriptsize, inner sep=1pt},
]

\node[lbl] at (-0.25,0) {Source};
\foreach \tok [count=\i, remember=\i as \lasti (initially 0)] in
  {I, wake, up, early, in, the, morning, and, drink, a, coffee, {.}}
{
  \ifnum\i=1
    \node[tok] (s\i) at (0,0) {\tok};
  \else
    \node[tok, right=1pt of s\lasti.base east, anchor=base west] (s\i) {\tok};
  \fi
}

\foreach \tok [count=\i from 13, remember=\i as \lasti (initially 12)] in
  {My, brother, comes, home, lately, in, the, evening, and, we, watch, TV, {.}}
{
  \ifnum\i=13
    \node[tok] (s\i) at (0,-0.75) {\tok};
  \else
    \node[tok, right=1pt of s\lasti.base east, anchor=base west] (s\i) {\tok};
  \fi
}

\node[lbl] at (-0.25,-2.55) {Generated};
\foreach \tok [count=\i, remember=\i as \lasti (initially 0)] in
  {I, wake, up, early, in, the, morning, and, drink, coffee, {.}}
{
  \ifnum\i=1
    \node[tok] (g\i) at (0,-2.55) {\tok};
  \else
    \node[tok, right=1pt of g\lasti.base east, anchor=base west] (g\i) {\tok};
  \fi
}

\foreach \tok [count=\i from 12, remember=\i as \lasti (initially 11)] in
  {My, brother, comes, home, late, in, the}
{
  \ifnum\i=12
    \node[tok] (g\i) at (0,-3.3) {\tok};
  \else
    \node[tok, right=1pt of g\lasti.base east, anchor=base west] (g\i) {\tok};
  \fi
}

\begin{scope}[on background layer]
  \node[hl, fill=matchblue, fit=(s5)(s6)] {};
  \node[hl, fill=matchblue, fit=(s18)(s19)] {};
  \node[hl, fill=matchblue, fit=(g17)(g18)] {};
  \node[hl, fill=draftred,   fit=(s7)(s10)] {};
  \node[hl, fill=draftgreen, fit=(s20)(s23)] {};
\end{scope}

\draw[-{Stealth[length=4pt]}, thick, black!70]
  ($(s19.south)+(0,-0.55)$) -- ($(s19.south)+(0,-0.08)$);
\node[ann, anchor=north, align=center, black!70]
  at ($(s19.south)+(0,-0.52)$) {estimated position (18 tokens generated)};

\node[ann, anchor=north west, align=left] at ($(g12.south west)+(0,-0.45)$) {
  \begin{tabular}{@{}l@{}}
    \textbf{N-gram} (earliest match): drafts
      \colorbox{draftred}{\strut morning and drink a} --- 0/4 accepted \\[2pt]
    \textbf{PAN-SD} (nearest match): drafts
      \colorbox{draftgreen}{\strut evening and we watch} --- 4/4 accepted \\[2pt]
    \textbf{Aggressive decoding}: no unique match; no speculation \\
  \end{tabular}
};

\end{tikzpicture}
\caption{The three methods at one decoding step. The generated suffix
\emph{in the} matches the source in two places (blue), so the longest-match
criterion alone cannot choose between them; the correction
\emph{lately\,$\rightarrow$\,late} is what prevents a longer, unambiguous match.
The N-gram approach takes the earliest occurrence and drafts from the wrong sentence, while
PAN-SD selects the occurrence nearest the estimated source position and
accepts all four drafted tokens. Aggressive decoding finds no unique match
and does not speculate. Tokens are shown at word level for readability.}
\label{fig:example}
\end{figure*}
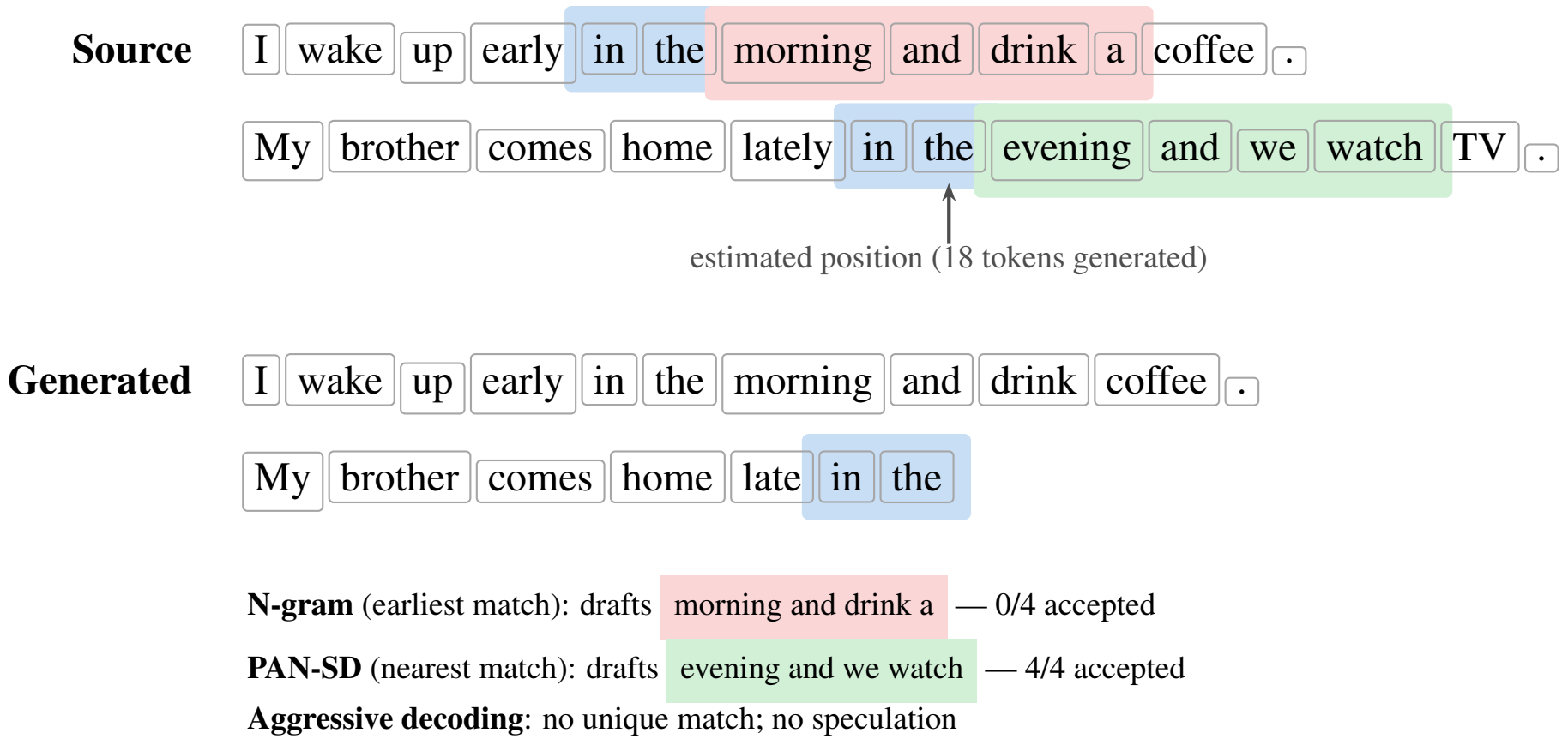

\subsection{Aggressive Decoding}
\label{subsec:aggressive}

Aggressive decoding \citep{sun-etal-2021-instantaneous} restricts the search to the input, $s = x$, and imposes a uniqueness condition: starting from a minimal suffix length, it grows $m$ until $|P^{(m)}| = 1$ and drafts from the single remaining position. Speculation is thus triggered only when the alignment between output and source is unambiguous.

This criterion yields high acceptance -- a unique match occurs nowhere else in the source, so the drafted continuation is very likely correct -- but speculation is triggered less often. After an edit, the generated suffix may match several source positions for many steps, and the model decodes autoregressively until uniqueness is restored.

We adopt only the aggressive decoding component of \citet{sun-etal-2021-instantaneous}, whose full system is termed shallow aggressive decoding; their second contribution, the shallow decoder, is specific to the encoder--decoder architecture and does not transfer to decoder-only LLMs. We further note a deviation from the original formulation -- vLLM caps the number of speculated tokens per step at $k$, whereas the original method places no limit on the AD length. Our results therefore correspond to a length-capped variant, a distinction that matters because \citet{sun-etal-2021-instantaneous} report that capping this length degrades speedup substantially. As the original implementation targets encoder--decoder models in pure PyTorch, we reimplement the method for decoder-only LLMs within vLLM.

\subsection{N-gram Speculative Decoding}
\label{subsec:ngram}

N-gram speculative decoding selects on length rather than uniqueness -- it takes the largest $m$ for which $P^{(m)} \neq \emptyset$, and among the resulting matches selects the earliest:
\begin{equation}
    i = \min P^{(m)}
\end{equation}
The vLLM implementation we use searches both input and output, $s = x \Vert o$. Since output positions follow input positions in $x \Vert o$, the earliest-match rule prefers the source whenever a maximal-length match occurs there, so including the output has little effect for GEC, where the output is a near-copy of the input.

Because speculation requires only that some match exists, it is triggered far more often than under AD's uniqueness criterion. The tie-breaking rule, however, is arbitrary with respect to the task -- when several source positions match equally well, the earliest is chosen irrespective of how far generation has progressed. For document-level GEC, where the same short span may recur many times, such ties are common and the earliest occurrence is frequently far from the region currently being corrected. This motivates PAN-SD.

\begin{table*}[t]
\centering\footnotesize
\begin{tabular}{@{}llllc rr r@{}}
\toprule
Dataset & Language & Split & $N$ & Chars & \shortstack{Gemma4-12B\\tokens} & \shortstack{Qwen3-8B\\tokens} & \shortstack{Error rate\\(\%)} \\
\midrule
UA-GEC & uk & train & 400 & 1141.7 $\pm$ 880.4 & 387.1 $\pm$ 275.8 & 573.1 $\pm$ 433.0 & 6.7 $\pm$ 3.9 \\
 & uk & dev & 1000 & 1051.5 $\pm$ 787.2 & 359.7 $\pm$ 252.6 & 528.2 $\pm$ 389.3 & 7.2 $\pm$ 4.2 \\
\midrule
Falko-MERLIN & de & train & 400 & 755.1 $\pm$ 489.0 & 179.2 $\pm$ 105.5 & 205.9 $\pm$ 125.1 & 16.3 $\pm$ 6.0 \\
 & de & dev & 530 & 777.8 $\pm$ 478.0 & 184.5 $\pm$ 104.0 & 212.2 $\pm$ 123.1 & 15.9 $\pm$ 5.9 \\
\midrule
Write \& Improve 2024 & en & train & 400 & 843.8 $\pm$ 440.4 & 178.3 $\pm$ 85.8 & 177.7 $\pm$ 85.9 & 10.5 $\pm$ 6.6 \\
 & en & dev & 1000 & 814.2 $\pm$ 462.1 & 172.3 $\pm$ 89.6 & 171.7 $\pm$ 89.7 & 10.5 $\pm$ 6.7 \\
\bottomrule
\end{tabular}
\caption{Statistics of the datasets used in our experiments. Token length is source-text length under each model's own tokenizer; error rate is computed using ERRANT. All length/rate columns report mean ± standard deviation across examples.}
\label{tab:dataset-stats}
\end{table*}

\begin{table*}[t]
\centering\footnotesize
\resizebox{\textwidth}{!}{%
\begin{tabular}{@{}lrrrrrrrrrrrr@{}}
\toprule
Model & \multicolumn{4}{c}{UA-GEC} & \multicolumn{4}{c}{Falko-MERLIN} & \multicolumn{4}{c}{Write \& Improve 2024} \\
\cmidrule(lr){2-5} \cmidrule(lr){6-9} \cmidrule(lr){10-13}
 & P & R & F\textsubscript{0.5} & Edit & P & R & F\textsubscript{0.5} & Edit & P & R & F\textsubscript{0.5} & Edit \\
\midrule
Gemma4-12B & 69.43 & 52.11 & 65.10 & 4.30 & 70.39 & 69.20 & 70.14 & 24.33 & 62.52 & 49.48 & 59.39 & 9.29 \\
Qwen3-8B & 68.73 & 43.30 & 61.51 & 2.49 & 65.69 & 61.07 & 64.71 & 21.45 & 60.01 & 44.21 & 56.01 & 8.96 \\
Qwen3-0.6B & 68.43 & 26.94 & 52.32 & 1.87 & 47.48 & 34.38 & 44.12 & 17.82 & 53.81 & 27.16 & 44.98 & 6.65 \\
\bottomrule
\end{tabular}%
}
\caption{Models' performance on the datasets used in our experiments. P stands for precision, R for recall, and Edit for edit rate.}
\label{tab:quality-edit}
\end{table*}

\subsection{Position-Aware N-gram Speculative Decoding}
\label{subsec:pansd}

PAN-SD keeps the longest-match criterion of N-gram and changes only how
ties are broken: rather than taking the earliest of the equally long
matches, it takes the one closest to where the model should currently be
in the source text. The search covers the input only, $s = x$. The
intuition is that GEC output is near-monotonically aligned with its
input -- if the model has emitted $t-1$ tokens, it is most likely working
on the region around the corresponding source position, so a match near
that region is more likely to continue correctly. PAN-SD therefore uses
the running count of generated tokens as a direct offset from the start
of the source text, i.e.\ from the end of the instruction prefix -- the
first output token corresponds to the first source token, the thirtieth
to the thirtieth, and so on.

Formally, let $c$ be the length of the instruction prefix and let
\begin{equation}
    \hat{p} = c + \min(t,\; n-c)
\end{equation}
be the estimated source position at step $t$; the $\min$ keeps the
estimate at the end of the source once the output grows longer than it.
With $m^\ast = \max \{\, m : P^{(m)} \neq \emptyset \,\}$ being the maximal
suffix length, PAN-SD selects
\begin{equation}
    i^\ast = \min\, \operatorname*{arg\,min}_{i \in P^{(m^\ast)}}
    \bigl|\, (i + m^\ast) - \hat{p} \,\bigr|,
\end{equation}
i.e.\ the longest match whose continuation begins nearest $\hat{p}$,
with the remaining ties broken by taking the earliest position. The rule adds
no model, no training, and no additional forward passes -- the only extra
work per step is comparing candidate positions against a running counter.

The three methods are thus different answers to the same question: aggressive decoding requires uniqueness and is conservative, N-gram requires only length and breaks ties arbitrarily, and PAN-SD requires only length but breaks ties by alignment. Figure~\ref{fig:example} illustrates a case where each selects a different position. We expect PAN-SD to improve acceptance rate over N-gram. Its comparison with aggressive decoding involves a trade-off: PAN-SD speculates far more often, while AD's uniqueness condition makes each draft more reliable. We evaluate these methods in the next section.

\section{Experiments}

\subsection{Methodology}

To evaluate the effectiveness of different SD methods in the GEC task, we benchmark models on a single NVIDIA A100 80GB GPU using vLLM 0.24.0 and compare the SD methods against autoregressive decoding. The models were run with the thinking process disabled, so they returned only the corrected version of the text. We use greedy decoding in all experiments. The model deployment parameters are given in Appendix~\ref{sec:appendix}.

Following the methodology of previous work, we report throughput, i.e.\ the number of output tokens generated per second, as the main metric, and the acceptance rate as supplementary information. We also wanted to check whether SD methods change the quality of the outputs. The PAN-SD outputs changed the F\textsubscript{0.5} score by at most 0.15 F\textsubscript{0.5} points compared to the autoregressive run, which is within the range of variation observed across repeated autoregressive runs.\footnote{These differences arise from batch-dependent numerical
non-determinism in vLLM inference, which can occasionally alter
greedy token choices.}

Each method (N-gram, PAN-SD, AD) is tested with different numbers of speculative tokens ($k$). The common values of $k$ for SD lie between 3 and 7. However, due to the very high overlap between input and output in the GEC task, we test $k$ values from 5 up to 30. For the N-gram and PAN-SD methods we additionally vary the minimum $n$-gram length from 1 to 3, as higher values trigger the SD mechanism less often but with a higher acceptance rate, which may affect the results. All methods and their configurations are tested across batch sizes from 1 to 128, where batch size denotes the maximum number of examples processed at once (the concurrency cap), a factor shown in previous work to strongly influence the effectiveness of SD~\cite{liu2026speculativedecodingperformanceillusion}.

We also benchmark the standard speculative decoding method, which uses a smaller version of the same model to draft tokens, in order to compare it with the prompt-based approaches in the GEC task.

Every configuration is run twice, and the final throughput is the mean of the two runs. The standard deviation across runs was below 1\% in most cases (never higher than 2\%), so we consider throughput benchmarking to be a stable measurement with little noise between identical runs.

\begin{table*}[t]
\centering\footnotesize
\begin{tabular}{@{}lrrrrr@{}}
\toprule
Model, dataset & $b=1$ & $b=4$ & $b=16$ & $b=64$ & $b=128$ \\
\midrule
Gemma4-12B, UA-GEC & 8.95$\times$ & 6.48$\times$ & 3.68$\times$ & 2.38$\times$ & 1.97$\times$ \\
Gemma4-12B, W\&I 2024 & 5.47$\times$ & 4.14$\times$ & 2.68$\times$ & 1.85$\times$ & 1.50$\times$ \\
Gemma4-12B, Falko-MERLIN & 2.90$\times$ & 2.34$\times$ & 1.91$\times$ & 1.53$\times$ & 1.30$\times$ \\
Qwen3-8B, UA-GEC & 12.24$\times$ & 8.39$\times$ & 3.95$\times$ & 2.30$\times$ & 2.05$\times$ \\
Qwen3-8B, W\&I 2024 & 5.78$\times$ & 4.42$\times$ & 2.48$\times$ & 1.42$\times$ & 1.26$\times$ \\
Qwen3-8B, Falko-MERLIN & 3.43$\times$ & 2.81$\times$ & 1.92$\times$ & 1.23$\times$ & 1.07$\times$ \\
\midrule
mean & 6.46$\times$ & 4.76$\times$ & 2.77$\times$ & 1.78$\times$ & 1.52$\times$ \\
\bottomrule
\end{tabular}
\caption{Best serving throughput speedup vs. autoregressive decoding per model/dataset/batch size. Speedup is the output-token throughput ratio, mean over runs.}
\label{tab:best-speedup}
\end{table*}

\begin{table}[t]
\centering\footnotesize
\begin{tabular}{@{}llrrrrr@{}}
\toprule
& & & \multicolumn{4}{c}{Speedup at batch size} \\
\cmidrule(lr){4-7}
Method & $n$ & Acc.\ & 1 & 16 & 64 & 128 \\
\midrule
\multirow{3}{*}{PAN-SD}
 & 1 & 49.7 & \textbf{5.10} & \textbf{2.54} & 1.56 & 1.31 \\
 & 2 & 59.3 & 4.21 & 2.47 & \textbf{1.63} & \textbf{1.38} \\
 & 3 & 63.1 & 3.59 & 2.30 & 1.60 & 1.37 \\
\midrule
\multirow{3}{*}{N-gram}
 & 1 & 42.6 & 4.70 & 2.30 & 1.42 & 1.19 \\
 & 2 & 54.7 & 4.14 & 2.38 & 1.57 & 1.33 \\
 & 3 & 60.2 & 3.56 & 2.26 & 1.57 & 1.35 \\
\midrule
AD & -- & 57.0 & 4.36 & 2.49 & 1.61 & 1.36 \\
\bottomrule
\end{tabular}
\caption{Effect of the minimum n-gram length $n$, averaged over both models, all three datasets and all $k$. Acc. stands for acceptance rate in \%. AD has no min\_ngram knob (uniqueness alone determines match length), so it is reported as a single averaged row.}
\label{tab:minn}
\end{table}

\subsection{Datasets}
In our experiments, we use three MultiGEC-2025 datasets: UA-GEC \cite{syvokon-etal-2023-ua}, Falko-MERLIN \cite{boyd-2018-using}, and Write \& Improve 2024 (W\&I) \cite{nicholls_caines_buttery_2024}. We chose these datasets because they cover three different languages, exhibit different error rates, and operate at the document level rather than the sentence level, which allows us to test a range of scenarios that simulate realistic use cases.

To obtain enough examples for speculative decoding benchmarking, we sampled 400 random examples from the original training split of each dataset for fine-tuning and merged the remaining training examples into the development split, thereby enlarging the evaluation set. For UA-GEC and Write \& Improve 2024, we further subsampled 1000 examples from the enlarged development sets in order to limit benchmarking wall-clock time. These splits allowed us both to train models with performance competitive with previously reported results on these benchmarks and to conduct robust benchmarking even for large batch sizes. Detailed statistics for the datasets are given in Table~\ref{tab:dataset-stats}.

\subsection{Models}

For our experiments, we benchmark two models:
\begin{itemize}
    \item fine-tuned \textbf{google/gemma-4-12b-it}~\cite{gemmateam2026gemma4technicalreport}
    \item fine-tuned \textbf{Qwen/Qwen3-8B}~\cite{yang2025qwen3technicalreport}
\end{itemize}

We also use a fine-tuned \textbf{Qwen/Qwen3-0.6B} model as a draft model for the Qwen3-8B model. We selected these models based on their overall effectiveness, popularity, and diversity of origin. We restrict our study to moderate model sizes (8B--12B parameters), as models in this range have shown state-of-the-art performance on the GEC task, which we believe makes them practical, go-to options for professional GEC systems.

We fine-tune the models in order to reflect realistic deployment scenarios for GEC systems. We consider two criteria to be key to verifying that the fine-tuned models are adequate for our benchmarking:
\begin{itemize}
    \item performance competitive with previously reported results on the benchmarks used,
    \item generation of only the corrected version of the text, without any comments, explanations, or additional content.
\end{itemize}

Our evaluation shows that both criteria are fulfilled. 

Table~\ref{tab:quality-edit} presents the results on the development sets of the datasets used in our experiments and token-level edit rates. The scores were calculated using ERRANT~\cite{bryant-etal-2017-automatic} within the gec-metrics library~\cite{goto-etal-2025-gec}. For token-level edit rates, we tokenize the source and model prediction with the model's own tokenizer and compute the \texttt{difflib}-aligned edit distance between them, normalized by the number of prediction tokens.

\section{Results}

Table~\ref{tab:best-speedup} reports the best speedups over autoregressive decoding. These results confirm the findings of \citet{liu2026speculativedecodingperformanceillusion} that gains from speculative decoding diminish as batch size grows.

\subsection{Impact of Model Edit Rate}

Gains also vary sharply across datasets, tracking the token-level edit rates of Table~\ref{tab:quality-edit} -- what limits acceptance is how far the generated text diverges from the source, not how many errors the references annotate. On UA-GEC the models rewrite only 2.5--4.3\% of the tokens and speedups are largest, reaching 12.24$\times$ for Qwen3-8B at batch size~1; on Falko-MERLIN they rewrite 21.5--24.3\% and speedups are smallest. Prompt-based speculative decoding is therefore most effective on lightly edited text.

\begin{table}[t]
\centering\footnotesize
\setlength{\tabcolsep}{4pt}
\begin{tabular}{@{}llrrrrrr@{}}
\toprule
& & \multicolumn{2}{c}{Acc.\ rate} & \multicolumn{2}{c}{$b{=}1$} & \multicolumn{2}{c}{$b{=}128$} \\
\cmidrule(lr){3-4} \cmidrule(lr){5-6} \cmidrule(lr){7-8}
Dataset & $k$ & PAN & Draft & PAN & Draft & PAN & Draft \\
\midrule
\multirow{2}{*}{UA-GEC}
 & 5  & 93.2 & \textbf{96.6} & \textbf{4.12} & 0.87 & \textbf{1.61} & 1.03 \\
 & 30 & 70.7 & \textbf{82.7} & \textbf{10.17} & 0.62 & \textbf{2.05} & 1.03 \\
\midrule
\multirow{2}{*}{\shortstack{Falko-\\MERLIN}}
 & 5  & 66.7 & \textbf{79.5} & \textbf{2.19} & 0.72 & \textbf{1.07} & 0.92 \\
 & 30 & 24.0 & \textbf{36.8} & \textbf{2.65} & 0.29 & \textbf{0.77} & 0.38 \\
\midrule
\multirow{2}{*}{W\&I 2024}
 & 5  & 79.0 & \textbf{88.5} & \textbf{2.97} & 0.78 & \textbf{1.26} & 0.98 \\
 & 30 & 38.9 & \textbf{54.1} & \textbf{4.39} & 0.40 & \textbf{1.03} & 0.54 \\
\bottomrule
\end{tabular}
\caption{PAN-SD ($n{=}2$) against draft-model speculative decoding for Qwen3-8B, with Qwen3-0.6B as the draft model. PAN stands for PAN-SD and Draft stands for draft-model speculative decoding.}
\label{tab:draftmodel}
\end{table}

\begin{table}[t]
\centering\footnotesize
\begin{tabular}{@{}llrrrr@{}}
\toprule
Dataset & $k$ & $b{=}1$ & $b{=}16$ & $b{=}64$ & $b{=}128$ \\
\midrule
\multirow{4}{*}{UA-GEC}
 & 5 & 4.42 & 2.79 & 1.84 & 1.64 \\
 & 10 & 6.96 & 3.44 & 2.13 & 1.92 \\
 & 20 & 10.06 & 3.94 & \textbf{2.29} & \textbf{2.05} \\
 & 30 & \textbf{12.24} & \textbf{3.95} & 2.23 & 1.99 \\
\midrule
\multirow{4}{*}{\shortstack{Falko-\\MERLIN}}
 & 5 & 2.67 & \textbf{1.92} & \textbf{1.22} & \textbf{1.07} \\
 & 10 & 3.13 & 1.91 & 1.10 & 0.97 \\
 & 20 & 3.33 & 1.73 & 0.90 & 0.76 \\
 & 30 & \textbf{3.43} & 1.46 & 0.74 & 0.62 \\
\midrule
\multirow{4}{*}{W\&I 2024}
 & 5 & 3.48 & 2.34 & \textbf{1.41} & \textbf{1.25} \\
 & 10 & 4.61 & \textbf{2.46} & 1.37 & 1.21 \\
 & 20 & 5.33 & 2.36 & 1.22 & 1.03 \\
 & 30 & \textbf{5.78} & 2.07 & 1.03 & 0.87 \\
\bottomrule
\end{tabular}
\caption{Qwen3-8B PAN-SD ($n{=}1$) speedup over autoregressive decoding across $k$ and batch size. Bold marks the fastest $k$ per column within each dataset block.}
\label{tab:qwen3-pa-n1-k}
\end{table}

\subsection{Prompt-Based Methods Comparison}
Table~\ref{tab:minn} presents the effect of the minimum n-gram length for N-gram and PAN-SD. PAN-SD attains a higher acceptance rate than N-gram at every value of $n$, confirming that position-aware selection among the longest matches provides real value. Increasing $n$ always raises the acceptance rate, but not always the throughput -- at small batch sizes, a lower $n$ gives better results, because triggering speculation more often matters more than accepting a larger fraction of the drafted tokens. With few sequences decoded at once, the GPU is far from fully used, so verifying a draft that is later rejected costs almost nothing. As the batch grows, the forward pass uses the GPU fully, rejected tokens take capacity away from other sequences, and the ordering inverts. At the largest batch sizes, $n{=}2$ appears to be the most promising, balancing the acceptance rate against how often speculation is triggered.

Aggressive decoding sets no minimum length, but its uniqueness condition places it on the same trade-off -- its acceptance rate of 57.0\% falls between PAN-SD at $n{=}1$ and $n{=}2$, so the adaptive criterion behaves much like a fixed minimum length of two. Throughput follows accordingly: PAN-SD is 17\% faster at batch size~1, where AD's conservative triggering costs it most, but the gap narrows to 1--2\% at batch sizes 64 and 128.
\subsection{Comparison with Standard Speculative Decoding}
Table~\ref{tab:draftmodel} compares PAN-SD with $n{=}2$ for Qwen3-8B against standard speculative decoding with Qwen3-0.6B as the draft model. The draft model attains the higher acceptance rate in every configuration, yet its throughput is far lower: across the full sweep of 60 configurations it is slower than autoregressive decoding in 53, and never exceeds it by more than 9\%. The seven exceptions all occur on UA-GEC, the dataset with the lowest edit rate and hence the closest agreement between draft and target model, at batch size 16 or higher. The gap to PAN-SD is the widest at $k{=}30$ and batch size~1.

Each decoding step requires $k$ sequential draft-model forward passes, and at batch size~1 these are dominated by fixed per-step overhead rather than by draft-model size, so speculating $k$ tokens costs roughly $k{+}1$ passes to produce at most $k{+}1$ tokens, and throughput degrades as $k$ grows. The batch size effect is reversed relative to the prompt-based methods -- larger batches amortize this overhead across sequences, so standard speculative decoding improves slightly with batch size while PAN-SD declines. These results confirm on GEC the finding of \citet{yan-etal-2025-decoding} that draft-model speedup depends primarily on draft-model latency rather than draft quality.

\begin{table*}[t]
\centering\footnotesize
\begin{tabular}{@{}llrrrrrrr@{}}
\toprule
& & & & \multicolumn{4}{c}{Accepted length at $k$} & \\
\cmidrule(lr){5-8}
Dataset & Model & $e$ (\%) & $1/e$ & 5 & 10 & 20 & 30 & $\Delta$ \\
\midrule
\multirow{2}{*}{UA-GEC}
 & Gemma4-12B & 3.40 & 29.41 & 5.26 & 8.53 & 12.97 & 15.75 & +2.78 \\
 & Qwen3-8B & 2.02 & 49.61 & 5.50 & 9.26 & 15.07 & 19.29 & +4.22 \\
\midrule
\multirow{2}{*}{\shortstack{Falko-\\MERLIN}}
 & Gemma4-12B & 16.87 & 5.93 & 3.44 & 4.25 & 4.76 & 4.91 & +0.15 \\
 & Qwen3-8B & 14.50 & 6.90 & 3.69 & 4.72 & 5.46 & 5.69 & +0.23 \\
\midrule
\multirow{2}{*}{W\&I 2024}
 & Gemma4-12B & 7.37 & 13.58 & 4.36 & 6.16 & 7.86 & 8.59 & +0.73 \\
 & Qwen3-8B & 6.92 & 14.45 & 4.43 & 6.33 & 8.16 & 8.96 & +0.80 \\
\bottomrule
\end{tabular}
\caption{PAN-SD ($n{=}1$) mean accepted length at batch size~1, compared with the break spacing $1/e$, where $e$ is the copy-break rate: the share of output tokens that the model writes itself or that directly follow a deletion. $\Delta$ is the gain in mean accepted length from $k{=}20$ to $k{=}30$.}
\label{tab:accepted-length-ceiling}
\end{table*}

\section{Analysis}

Table~\ref{tab:qwen3-pa-n1-k} shows the effect of $k$ across batch sizes for Qwen3-8B with PAN-SD at minimum n-gram length $n{=}1$. At batch size~1 the optimal $k$ lies far beyond the range considered in previous speculative decoding work, which typically caps $k$ at around 7 -- on UA-GEC, raising $k$ from 5 to 30 improves the speedup from 4.42$\times$ to 12.24$\times$. Since 30 is the largest value we tested and is selected in every setting at batch size~1, we report it as a lower bound on the optimum.

The benefit of a larger budget depends on how far the model copies before it must make a correction. We call such a point a \emph{copy break}: a token the model writes itself, or the first token after a deletion. The \emph{copy-break rate} $e$ is the share of output tokens that are copy breaks, and its inverse, the \emph{break spacing} $1/e$, is the mean number of output tokens per break, counting the break itself.\footnote{We compute $e$ on the autoregressive outputs, aligned with the source using \texttt{difflib} on the model's own tokens, and pool it over the dataset.} Since a copied draft is accepted only up to the next break, the break spacing approximately bounds the mean accepted length, whatever the budget $k$. Here, accepted length counts the tokens produced per verification step, including the one token the target model always adds itself.

Table~\ref{tab:accepted-length-ceiling} reports $e$, $1/e$ and the accepted length of PAN-SD at $n{=}1$. The accepted length stays below $1/e$ everywhere, and a larger $k$ helps most where $1/e$ is large. On Falko-MERLIN, where a break comes every 6--7 tokens, raising $k$ from 20 to 30 adds only about 0.2 tokens; on UA-GEC, where it comes every 30--50 tokens, the same step adds 2.8--4.2 tokens and the accepted length is still climbing. The remaining gap to $1/e$ comes from the budget $k$, which splits long copy runs into several steps, and from the drafter, which does not always find its place in the source right after an edit.

Drafting far beyond the break spacing is nearly free at batch size~1, where the GPU is far from fully used, but not at larger batch sizes, where verification cost grows with both $k$ and the number of sequences. The optimal $k$ therefore falls as the batch grows, most where $1/e$ is lowest: on Falko-MERLIN at batch size~128, $k{=}5$ still gives a 1.07$\times$ speedup, while $k{=}30$ slows decoding down to 0.62$\times$ (Table~\ref{tab:qwen3-pa-n1-k}).

Selecting $k$ thus depends on the copy-break rate and the expected batch size. The value of $e$ can be estimated from a small sample of model outputs without running speculative decoding.

\section{Conclusions}

We presented the first systematic study of prompt-based speculative decoding for grammatical error correction with decoder-only LLMs under batched serving, covering two models, three languages, and batch sizes of up to 128. Prompt-based drafting is highly effective for this task, reaching a 12.24$\times$ speedup at batch size~1 and consistently outperforming a draft-model baseline that achieves higher acceptance rates but is slower than autoregressive decoding in 53 of 60 configurations.

We introduced PAN-SD, a position-aware variant of n-gram speculative decoding that breaks ties among equally long matches by alignment with the source rather than by the earliest occurrence. It improves the acceptance rate in all configurations and the throughput in most, at no additional cost.

Our analysis shows that the gains are highest for small batches and lightly edited text. In these cases, the optimal value of $k$ can reach 30, whereas typical values in previous work were around 3--7. The analysis also shows that both the batch size and the copy-break rate should be considered when choosing an appropriate value of $k$.   

\section*{Limitations}
First, we evaluate only a single neural-network-based approach to speculative decoding, namely drafting with a smaller model from the same family. More advanced draft models may yield better results than the setup considered here.

Second, all experiments were conducted on a single NVIDIA A100 80GB GPU using the vLLM framework. Since the benefit of speculative decoding depends on the balance between compute and memory bandwidth, the results may differ on other accelerators or inference frameworks.

Third, our evaluation covers only three datasets and three languages. Broader coverage of languages, datasets, and domains would be needed to confirm how generally our findings hold.

Finally, we benchmark only two models of moderate size (8B--12B parameters). The methods may behave differently for smaller or substantially larger models.

\bibliography{custom}

\appendix

\section{Inference Details}
\label{sec:appendix}

Inference speed was measured by deploying each model as a serving endpoint with \texttt{vllm serve} and issuing benchmark requests against it with the \texttt{vllm bench serve} client. Since the client and server ran on the same machine or local network, network latency had no meaningful effect on the measured throughput.

The following prompt was used for both fine-tuning and inference:

\begin{tcolorbox}[colback=gray!10, colframe=gray!60, boxrule=0.5pt, arc=2pt, left=6pt, right=6pt, top=6pt, bottom=6pt]
\ttfamily
Correct all language errors in the following text. Return only the corrected text. Text to correct: \\
\{source\_text\}
\end{tcolorbox}

Table~\ref{tab:vllm-serve-params} shows the deployment parameters. We set the \texttt{gpu-memory-utilization} parameter to 0.8 because, for larger values of $k$ and batch size, benchmarking failed due to CUDA out-of-memory errors at higher \texttt{gpu-memory-utilization} values. We also disabled prefix caching due to repeated benchmarking runs. We use the default \texttt{max\_ngram\_length} of 5, as larger values yielded no measurable difference in speedup.

\section{Model training}
We train our models using the hyperparameters listed in Table~\ref{tab:finetune-hparams}. We did not perform an extensive hyperparameter search, as the contribution of this work is the benchmarking of speculative decoding rather than achieving state-of-the-art accuracy on the individual datasets. The resulting models nevertheless achieve performance competitive with previously reported results.

\begin{table}[t]
\centering\footnotesize
\begin{tabular}{@{}ll@{}}
\toprule
Parameter & Value \\
\midrule
\texttt{-{}-max-model-len} & 10000 \\
\texttt{-{}-max-num-batched-tokens} & 10000 \\
\texttt{-{}-max-num-seqs} & 128 \\
\texttt{-{}-gpu-memory-utilization} & 0.8 \\
\texttt{-{}-no-enable-prefix-caching} & True \\
\texttt{-{}-language-model-only} & Gemma4-12B only \\
\texttt{-{}-max\_ngram\_length} & 5 \\
\texttt{temperature} & 0 \\
\texttt{seed} & 42 \\
\texttt{max\_new\_tokens} & 5000 \\
\bottomrule
\end{tabular}
\caption{\texttt{vllm serve} launch parameters used to deploy the fine-tuned
checkpoints in all experiments (throughput benchmarking and quality
evaluation). \texttt{max\_ngram\_length} applies only to the N-gram and
PAN-SD runs; autoregressive and quality-evaluation runs use no
speculative config and no thinking. Generation-time settings
(temperature/seed/max\_new\_tokens) are applied client-side by the
benchmarking and evaluation scripts, not as \texttt{vllm serve} flags.}
\label{tab:vllm-serve-params}
\end{table}

\begin{table}[t]
\centering\footnotesize
\begin{tabular}{@{}ll@{}}
\toprule
Hyperparameter & Value \\
\midrule
Epochs & 2 \\
Per-device batch size & 1 \\
Gradient accumulation steps & 8 \\
Learning rate & 2e-5 \\
LR scheduler & linear \\
Warmup steps & 5 \\
Optimizer & AdamW (8-bit) \\
Precision & bf16 \\
\bottomrule
\end{tabular}
\caption{Fine-tuning hyperparameters, identical across all three fine-tuned models (Gemma4-12B, Qwen3-8B, Qwen3-0.6B) -- full fine-tuning (no LoRA/PEFT).}
\label{tab:finetune-hparams}
\end{table}

\begin{table*}[t]
\centering\footnotesize
\setlength{\tabcolsep}{4pt}
\newcommand{\spd}[1]{\,{\scriptsize(#1$\times$)}}
\begin{tabular}{@{}ll rr rrrrr@{}}
\toprule
 & & \multicolumn{2}{c}{Acceptance} & \multicolumn{5}{c}{Output throughput tok/s (speedup vs.\ Autoregressive) at batch size} \\
\cmidrule(lr){3-4}\cmidrule(lr){5-9}
$k$ & Setup & Rate\,\% & Length &1 & 4 & 16 & 64 & 128 \\
\midrule
-- & Autoregressive & -- & -- & 51 & 192 & 618 & 1279 & 1668 \\
\midrule
\multirow{7}{*}{5} & PAN-SD $n{=}1$ & 85.2 & 5.26 & 211\spd{4.11} & 668\spd{3.47} & 1804\spd{2.92} & 2948\spd{2.30} & 3164\spd{1.90} \\
 & PAN-SD $n{=}2$ & 89.9 & 5.49 & 194\spd{3.77} & 606\spd{3.15} & 1679\spd{2.72} & 2852\spd{2.23} & 3147\spd{1.89} \\
 & PAN-SD $n{=}3$ & 91.1 & 5.55 & 178\spd{3.46} & 552\spd{2.87} & 1560\spd{2.52} & 2747\spd{2.15} & 3103\spd{1.86} \\
 & N-gram $n{=}1$ & 78.6 & 4.93 & 205\spd{3.99} & 653\spd{3.39} & 1764\spd{2.86} & 2912\spd{2.28} & 3129\spd{1.88} \\
 & N-gram $n{=}2$ & 86.5 & 5.32 & 192\spd{3.73} & 596\spd{3.10} & 1639\spd{2.65} & 2826\spd{2.21} & 3128\spd{1.88} \\
 & N-gram $n{=}3$ & 89.4 & 5.47 & 178\spd{3.46} & 556\spd{2.89} & 1566\spd{2.53} & 2775\spd{2.17} & 3100\spd{1.86} \\
 & AD & 89.1 & 5.46 & 198\spd{3.86} & 617\spd{3.21} & 1686\spd{2.73} & 2852\spd{2.23} & 3151\spd{1.89} \\
\midrule
\multirow{7}{*}{10} & PAN-SD $n{=}1$ & 75.5 & 8.53 & 314\spd{6.11} & 902\spd{4.69} & 2146\spd{3.47} & 3030\spd{2.37} & 3238\spd{1.94} \\
 & PAN-SD $n{=}2$ & 82.6 & 9.23 & 273\spd{5.31} & 809\spd{4.20} & 2055\spd{3.32} & \textbf{3045}\spd{2.38} & \textbf{3285}\spd{1.97} \\
 & PAN-SD $n{=}3$ & 84.3 & 9.40 & 240\spd{4.68} & 725\spd{3.77} & 1905\spd{3.08} & 2909\spd{2.27} & 3156\spd{1.89} \\
 & N-gram $n{=}1$ & 66.3 & 7.62 & 298\spd{5.81} & 858\spd{4.46} & 2007\spd{3.25} & 2833\spd{2.21} & 3037\spd{1.82} \\
 & N-gram $n{=}2$ & 77.3 & 8.72 & 270\spd{5.25} & 787\spd{4.09} & 1973\spd{3.19} & 2939\spd{2.30} & 3176\spd{1.90} \\
 & N-gram $n{=}3$ & 81.6 & 9.16 & 240\spd{4.67} & 710\spd{3.69} & 1887\spd{3.05} & 2878\spd{2.25} & 3146\spd{1.89} \\
 & AD & 81.3 & 9.10 & 285\spd{5.55} & 840\spd{4.36} & 2089\spd{3.38} & 3042\spd{2.38} & 3257\spd{1.95} \\
\midrule
\multirow{7}{*}{20} & PAN-SD $n{=}1$ & 60.7 & 12.97 & 405\spd{7.88} & 1136\spd{5.90} & \textbf{2272}\spd{3.68} & 2849\spd{2.23} & 2996\spd{1.80} \\
 & PAN-SD $n{=}2$ & 69.9 & 14.78 & 334\spd{6.50} & 970\spd{5.04} & 2235\spd{3.62} & 3023\spd{2.36} & 3178\spd{1.91} \\
 & PAN-SD $n{=}3$ & 72.5 & 15.27 & 279\spd{5.42} & 835\spd{4.34} & 2058\spd{3.33} & 2907\spd{2.27} & 3075\spd{1.84} \\
 & N-gram $n{=}1$ & 50.0 & 10.93 & 377\spd{7.33} & 1068\spd{5.55} & 2064\spd{3.34} & 2599\spd{2.03} & 2711\spd{1.63} \\
 & N-gram $n{=}2$ & 62.6 & 13.48 & 329\spd{6.41} & 953\spd{4.95} & 2145\spd{3.47} & 2873\spd{2.25} & 3005\spd{1.80} \\
 & N-gram $n{=}3$ & 68.2 & 14.63 & 279\spd{5.43} & 825\spd{4.29} & 2027\spd{3.28} & 2871\spd{2.24} & 3051\spd{1.83} \\
 & AD & 68.2 & 14.44 & 354\spd{6.90} & 1019\spd{5.29} & 2268\spd{3.67} & 3002\spd{2.35} & 3138\spd{1.88} \\
\midrule
\multirow{7}{*}{30} & PAN-SD $n{=}1$ & 50.6 & 15.75 & \textbf{460}\spd{8.95} & \textbf{1248}\spd{6.48} & 2220\spd{3.59} & 2706\spd{2.12} & 2783\spd{1.67} \\
 & PAN-SD $n{=}2$ & 60.2 & 18.55 & 367\spd{7.14} & 1031\spd{5.36} & 2182\spd{3.53} & 2826\spd{2.21} & 2928\spd{1.76} \\
 & PAN-SD $n{=}3$ & 63.0 & 19.35 & 302\spd{5.87} & 882\spd{4.58} & 2006\spd{3.25} & 2787\spd{2.18} & 2924\spd{1.75} \\
 & N-gram $n{=}1$ & 39.8 & 12.80 & 423\spd{8.24} & 1147\spd{5.96} & 1892\spd{3.06} & 2319\spd{1.81} & 2374\spd{1.42} \\
 & N-gram $n{=}2$ & 52.2 & 16.53 & 363\spd{7.06} & 1010\spd{5.25} & 2058\spd{3.33} & 2646\spd{2.07} & 2750\spd{1.65} \\
 & N-gram $n{=}3$ & 58.0 & 18.35 & 301\spd{5.86} & 870\spd{4.52} & 1966\spd{3.18} & 2722\spd{2.13} & 2852\spd{1.71} \\
 & AD & 58.3 & 18.00 & 392\spd{7.63} & 1084\spd{5.63} & 2222\spd{3.59} & 2823\spd{2.21} & 2941\spd{1.76} \\
\bottomrule
\end{tabular}
\caption{Gemma4-12B, UA-GEC. Each SD cell: output throughput (tok/s, mean over 2 runs, per-cell std $<1\%$) with speedup vs.\ the autoregressive baseline at the same batch size; best per column (over all setups and $k$) in \textbf{bold}. Acceptance rate/length are batch-invariant and reported once per setup.}
\label{tab:raw-gemma4_12b-ua_gec}
\end{table*}

\begin{table*}[t]
\centering\footnotesize
\setlength{\tabcolsep}{4pt}
\newcommand{\spd}[1]{\,{\scriptsize(#1$\times$)}}
\begin{tabular}{@{}ll rr rrrrr@{}}
\toprule
 & & \multicolumn{2}{c}{Acceptance} & \multicolumn{5}{c}{Output throughput tok/s (speedup vs.\ Autoregressive) at batch size} \\
\cmidrule(lr){3-4}\cmidrule(lr){5-9}
$k$ & Setup & Rate\,\% & Length &1 & 4 & 16 & 64 & 128 \\
\midrule
-- & Autoregressive & -- & -- & 89 & 341 & 1087 & 2269 & 2581 \\
\midrule
\multirow{8}{*}{5} & PAN-SD $n{=}1$ & 90.0 & 5.50 & 394\spd{4.42} & 1239\spd{3.63} & 3029\spd{2.79} & 4173\spd{1.84} & 4232\spd{1.64} \\
 & PAN-SD $n{=}2$ & 93.2 & 5.66 & 368\spd{4.12} & 1149\spd{3.37} & 2894\spd{2.66} & 4088\spd{1.80} & 4155\spd{1.61} \\
 & PAN-SD $n{=}3$ & 94.3 & 5.72 & 345\spd{3.87} & 1080\spd{3.17} & 2723\spd{2.51} & 3968\spd{1.75} & 4048\spd{1.57} \\
 & N-gram $n{=}1$ & 83.8 & 5.19 & 376\spd{4.21} & 1195\spd{3.50} & 2941\spd{2.71} & 4058\spd{1.79} & 4097\spd{1.59} \\
 & N-gram $n{=}2$ & 89.5 & 5.48 & 361\spd{4.04} & 1143\spd{3.35} & 2836\spd{2.61} & 3949\spd{1.74} & 4016\spd{1.56} \\
 & N-gram $n{=}3$ & 92.1 & 5.60 & 340\spd{3.81} & 1076\spd{3.16} & 2727\spd{2.51} & 3883\spd{1.71} & 3987\spd{1.54} \\
 & AD & 93.1 & 5.66 & 361\spd{4.05} & 1133\spd{3.32} & 2804\spd{2.58} & 3909\spd{1.72} & 4005\spd{1.55} \\
 & standard SD & 96.6 & 5.83 & 77\spd{0.87} & 291\spd{0.85} & 1094\spd{1.01} & 2475\spd{1.09} & 2656\spd{1.03} \\
\midrule
\multirow{8}{*}{10} & PAN-SD $n{=}1$ & 82.8 & 9.26 & 621\spd{6.96} & 1870\spd{5.49} & 3742\spd{3.44} & 4835\spd{2.13} & 4954\spd{1.92} \\
 & PAN-SD $n{=}2$ & 87.9 & 9.77 & 556\spd{6.23} & 1677\spd{4.92} & 3533\spd{3.25} & 4633\spd{2.04} & 4831\spd{1.87} \\
 & PAN-SD $n{=}3$ & 89.8 & 9.96 & 507\spd{5.68} & 1545\spd{4.53} & 3442\spd{3.17} & 4610\spd{2.03} & 4743\spd{1.84} \\
 & N-gram $n{=}1$ & 73.9 & 8.38 & 587\spd{6.58} & 1786\spd{5.24} & 3598\spd{3.31} & 4553\spd{2.01} & 4673\spd{1.81} \\
 & N-gram $n{=}2$ & 82.5 & 9.25 & 548\spd{6.14} & 1669\spd{4.89} & 3496\spd{3.22} & 4612\spd{2.03} & 4788\spd{1.85} \\
 & N-gram $n{=}3$ & 86.6 & 9.66 & 498\spd{5.58} & 1527\spd{4.48} & 3406\spd{3.13} & 4558\spd{2.01} & 4686\spd{1.82} \\
 & AD & 87.8 & 9.76 & 546\spd{6.11} & 1654\spd{4.85} & 3542\spd{3.26} & 4677\spd{2.06} & 4825\spd{1.87} \\
 & standard SD & 93.6 & 10.36 & 70\spd{0.78} & 257\spd{0.75} & 959\spd{0.88} & 2420\spd{1.07} & 2801\spd{1.09} \\
\midrule
\multirow{8}{*}{20} & PAN-SD $n{=}1$ & 71.1 & 15.07 & 898\spd{10.06} & 2494\spd{7.32} & 4280\spd{3.94} & 5198\spd{2.29} & \textbf{5298}\spd{2.05} \\
 & PAN-SD $n{=}2$ & 78.5 & 16.54 & 773\spd{8.66} & 2201\spd{6.46} & 4158\spd{3.83} & 5053\spd{2.23} & 5205\spd{2.02} \\
 & PAN-SD $n{=}3$ & 81.4 & 17.10 & 665\spd{7.45} & 1961\spd{5.75} & 3932\spd{3.62} & 4953\spd{2.18} & 5070\spd{1.96} \\
 & N-gram $n{=}1$ & 59.3 & 12.82 & 826\spd{9.26} & 2290\spd{6.72} & 3842\spd{3.54} & 4589\spd{2.02} & 4681\spd{1.81} \\
 & N-gram $n{=}2$ & 70.8 & 15.14 & 756\spd{8.47} & 2149\spd{6.30} & 3997\spd{3.68} & 4901\spd{2.16} & 5028\spd{1.95} \\
 & N-gram $n{=}3$ & 76.7 & 16.34 & 656\spd{7.35} & 1928\spd{5.66} & 3853\spd{3.55} & 4889\spd{2.15} & 5021\spd{1.95} \\
 & AD & 78.5 & 16.54 & 745\spd{8.35} & 2144\spd{6.29} & 4108\spd{3.78} & 5033\spd{2.22} & 5149\spd{1.99} \\
 & standard SD & 87.9 & 18.59 & 62\spd{0.70} & 227\spd{0.67} & 865\spd{0.80} & 2202\spd{0.97} & 2794\spd{1.08} \\
\midrule
\multirow{8}{*}{30} & PAN-SD $n{=}1$ & 62.1 & 19.29 & \textbf{1092}\spd{12.24} & \textbf{2859}\spd{8.39} & \textbf{4289}\spd{3.95} & 5065\spd{2.23} & 5149\spd{1.99} \\
 & PAN-SD $n{=}2$ & 70.7 & 21.83 & 908\spd{10.17} & 2474\spd{7.26} & 4274\spd{3.93} & \textbf{5207}\spd{2.30} & 5287\spd{2.05} \\
 & PAN-SD $n{=}3$ & 74.2 & 22.86 & 761\spd{8.52} & 2184\spd{6.41} & 4107\spd{3.78} & 5068\spd{2.23} & 5181\spd{2.01} \\
 & N-gram $n{=}1$ & 49.6 & 15.77 & 989\spd{11.08} & 2620\spd{7.69} & 3826\spd{3.52} & 4438\spd{1.96} & 4526\spd{1.75} \\
 & N-gram $n{=}2$ & 62.0 & 19.52 & 883\spd{9.90} & 2381\spd{6.98} & 3993\spd{3.68} & 4869\spd{2.15} & 4953\spd{1.92} \\
 & N-gram $n{=}3$ & 68.7 & 21.60 & 751\spd{8.41} & 2132\spd{6.25} & 3908\spd{3.60} & 4819\spd{2.12} & 4940\spd{1.91} \\
 & AD & 70.8 & 21.85 & 867\spd{9.72} & 2380\spd{6.98} & 4172\spd{3.84} & 5092\spd{2.24} & 5161\spd{2.00} \\
 & standard SD & 82.7 & 25.80 & 56\spd{0.62} & 207\spd{0.61} & 765\spd{0.70} & 2009\spd{0.89} & 2647\spd{1.03} \\
\bottomrule
\end{tabular}
\caption{Qwen3-8B, UA-GEC. Each SD cell: output throughput (tok/s, mean over 2 runs, per-cell std $<2\%$) with speedup vs.\ the autoregressive baseline at the same batch size; best per column (over all setups and $k$) in \textbf{bold}. Acceptance rate/length are batch-invariant and reported once per setup.}
\label{tab:raw-qwen3_8b-ua_gec}
\end{table*}

\begin{table*}[t]
\centering\footnotesize
\setlength{\tabcolsep}{4pt}
\newcommand{\spd}[1]{\,{\scriptsize(#1$\times$)}}
\begin{tabular}{@{}ll rr rrrrr@{}}
\toprule
 & & \multicolumn{2}{c}{Acceptance} & \multicolumn{5}{c}{Output throughput tok/s (speedup vs.\ Autoregressive) at batch size} \\
\cmidrule(lr){3-4}\cmidrule(lr){5-9}
$k$ & Setup & Rate\,\% & Length &1 & 4 & 16 & 64 & 128 \\
\midrule
-- & Autoregressive & -- & -- & 52 & 195 & 645 & 1456 & 1950 \\
\midrule
\multirow{7}{*}{5} & PAN-SD $n{=}1$ & 48.8 & 3.44 & 130\spd{2.52} & 423\spd{2.17} & \textbf{1230}\spd{1.91} & 2194\spd{1.51} & 2433\spd{1.25} \\
 & PAN-SD $n{=}2$ & 62.3 & 4.12 & 109\spd{2.11} & 366\spd{1.88} & 1099\spd{1.70} & 2205\spd{1.51} & \textbf{2533}\spd{1.30} \\
 & PAN-SD $n{=}3$ & 67.5 & 4.38 & 95\spd{1.85} & 323\spd{1.66} & 985\spd{1.53} & 2064\spd{1.42} & 2457\spd{1.26} \\
 & N-gram $n{=}1$ & 42.1 & 3.10 & 122\spd{2.36} & 399\spd{2.05} & 1160\spd{1.80} & 2094\spd{1.44} & 2336\spd{1.20} \\
 & N-gram $n{=}2$ & 58.8 & 3.94 & 108\spd{2.09} & 358\spd{1.84} & 1062\spd{1.65} & 2166\spd{1.49} & 2497\spd{1.28} \\
 & N-gram $n{=}3$ & 66.0 & 4.30 & 95\spd{1.85} & 326\spd{1.68} & 1001\spd{1.55} & 2082\spd{1.43} & 2490\spd{1.28} \\
 & AD & 57.8 & 3.89 & 116\spd{2.26} & 386\spd{1.98} & 1142\spd{1.77} & \textbf{2231}\spd{1.53} & 2530\spd{1.30} \\
\midrule
\multirow{7}{*}{10} & PAN-SD $n{=}1$ & 32.7 & 4.25 & 149\spd{2.88} & \textbf{456}\spd{2.34} & 1223\spd{1.90} & 1913\spd{1.31} & 2061\spd{1.06} \\
 & PAN-SD $n{=}2$ & 45.0 & 5.46 & 121\spd{2.35} & 395\spd{2.03} & 1145\spd{1.77} & 2077\spd{1.43} & 2335\spd{1.20} \\
 & PAN-SD $n{=}3$ & 50.7 & 6.03 & 103\spd{2.00} & 348\spd{1.78} & 1019\spd{1.58} & 2032\spd{1.40} & 2307\spd{1.18} \\
 & N-gram $n{=}1$ & 27.1 & 3.71 & 137\spd{2.65} & 419\spd{2.15} & 1100\spd{1.70} & 1728\spd{1.19} & 1878\spd{0.96} \\
 & N-gram $n{=}2$ & 41.3 & 5.12 & 119\spd{2.30} & 383\spd{1.96} & 1097\spd{1.70} & 1976\spd{1.36} & 2244\spd{1.15} \\
 & N-gram $n{=}3$ & 48.7 & 5.87 & 102\spd{1.99} & 341\spd{1.75} & 993\spd{1.54} & 1984\spd{1.36} & 2277\spd{1.17} \\
 & AD & 40.7 & 5.04 & 131\spd{2.54} & 420\spd{2.16} & 1200\spd{1.86} & 2046\spd{1.40} & 2261\spd{1.16} \\
\midrule
\multirow{7}{*}{20} & PAN-SD $n{=}1$ & 19.4 & 4.76 & 148\spd{2.87} & 452\spd{2.32} & 1064\spd{1.65} & 1435\spd{0.99} & 1522\spd{0.78} \\
 & PAN-SD $n{=}2$ & 28.3 & 6.47 & 118\spd{2.28} & 379\spd{1.95} & 1076\spd{1.67} & 1736\spd{1.19} & 1919\spd{0.98} \\
 & PAN-SD $n{=}3$ & 33.0 & 7.37 & 100\spd{1.94} & 338\spd{1.73} & 1015\spd{1.57} & 1813\spd{1.25} & 2031\spd{1.04} \\
 & N-gram $n{=}1$ & 15.5 & 4.08 & 136\spd{2.63} & 416\spd{2.13} & 956\spd{1.48} & 1280\spd{0.88} & 1355\spd{0.69} \\
 & N-gram $n{=}2$ & 25.1 & 5.99 & 117\spd{2.27} & 377\spd{1.94} & 1061\spd{1.65} & 1665\spd{1.14} & 1816\spd{0.93} \\
 & N-gram $n{=}3$ & 30.7 & 7.13 & 100\spd{1.93} & 333\spd{1.71} & 1002\spd{1.55} & 1776\spd{1.22} & 1987\spd{1.02} \\
 & AD & 25.1 & 5.85 & 129\spd{2.50} & 411\spd{2.11} & 1110\spd{1.72} & 1665\spd{1.14} & 1801\spd{0.92} \\
\midrule
\multirow{7}{*}{30} & PAN-SD $n{=}1$ & 13.9 & 4.91 & \textbf{150}\spd{2.90} & 448\spd{2.30} & 923\spd{1.43} & 1174\spd{0.81} & 1227\spd{0.63} \\
 & PAN-SD $n{=}2$ & 20.5 & 6.79 & 119\spd{2.31} & 383\spd{1.97} & 1011\spd{1.57} & 1527\spd{1.05} & 1636\spd{0.84} \\
 & PAN-SD $n{=}3$ & 24.2 & 7.82 & 99\spd{1.93} & 336\spd{1.72} & 956\spd{1.48} & 1581\spd{1.09} & 1748\spd{0.90} \\
 & N-gram $n{=}1$ & 10.7 & 4.19 & 136\spd{2.64} & 400\spd{2.06} & 765\spd{1.19} & 990\spd{0.68} & 1035\spd{0.53} \\
 & N-gram $n{=}2$ & 17.7 & 6.25 & 118\spd{2.28} & 373\spd{1.92} & 951\spd{1.47} & 1402\spd{0.96} & 1501\spd{0.77} \\
 & N-gram $n{=}3$ & 21.9 & 7.54 & 100\spd{1.94} & 332\spd{1.71} & 936\spd{1.45} & 1541\spd{1.06} & 1693\spd{0.87} \\
 & AD & 18.1 & 6.10 & 129\spd{2.50} & 399\spd{2.05} & 980\spd{1.52} & 1411\spd{0.97} & 1504\spd{0.77} \\
\bottomrule
\end{tabular}
\caption{Gemma4-12B, Falko-MERLIN. Each SD cell: output throughput (tok/s, mean over 2 runs, per-cell std $<1\%$) with speedup vs.\ the autoregressive baseline at the same batch size; best per column (over all setups and $k$) in \textbf{bold}. Acceptance rate/length are batch-invariant and reported once per setup.}
\label{tab:raw-gemma4_12b-falko_merlin}
\end{table*}

\begin{table*}[t]
\centering\footnotesize
\setlength{\tabcolsep}{4pt}
\newcommand{\spd}[1]{\,{\scriptsize(#1$\times$)}}
\begin{tabular}{@{}ll rr rrrrr@{}}
\toprule
 & & \multicolumn{2}{c}{Acceptance} & \multicolumn{5}{c}{Output throughput tok/s (speedup vs.\ Autoregressive) at batch size} \\
\cmidrule(lr){3-4}\cmidrule(lr){5-9}
$k$ & Setup & Rate\,\% & Length &1 & 4 & 16 & 64 & 128 \\
\midrule
-- & Autoregressive & -- & -- & 90 & 349 & 1211 & 2970 & 3672 \\
\midrule
\multirow{8}{*}{5} & PAN-SD $n{=}1$ & 53.9 & 3.69 & 239\spd{2.67} & 826\spd{2.37} & \textbf{2327}\spd{1.92} & 3636\spd{1.22} & \textbf{3922}\spd{1.07} \\
 & PAN-SD $n{=}2$ & 66.7 & 4.33 & 196\spd{2.19} & 695\spd{1.99} & 2111\spd{1.74} & \textbf{3653}\spd{1.23} & 3911\spd{1.07} \\
 & PAN-SD $n{=}3$ & 71.4 & 4.57 & 170\spd{1.90} & 611\spd{1.75} & 1903\spd{1.57} & 3397\spd{1.14} & 3802\spd{1.04} \\
 & N-gram $n{=}1$ & 47.6 & 3.38 & 223\spd{2.49} & 779\spd{2.23} & 2186\spd{1.81} & 3453\spd{1.16} & 3711\spd{1.01} \\
 & N-gram $n{=}2$ & 63.2 & 4.16 & 196\spd{2.19} & 687\spd{1.97} & 2084\spd{1.72} & 3506\spd{1.18} & 3819\spd{1.04} \\
 & N-gram $n{=}3$ & 69.5 & 4.48 & 170\spd{1.90} & 607\spd{1.74} & 1894\spd{1.56} & 3354\spd{1.13} & 3779\spd{1.03} \\
 & AD & 62.2 & 4.11 & 208\spd{2.33} & 723\spd{2.07} & 2131\spd{1.76} & 3596\spd{1.21} & 3825\spd{1.04} \\
 & standard SD & 79.5 & 4.98 & 65\spd{0.72} & 242\spd{0.69} & 918\spd{0.76} & 2700\spd{0.91} & 3373\spd{0.92} \\
\midrule
\multirow{8}{*}{10} & PAN-SD $n{=}1$ & 37.4 & 4.72 & 280\spd{3.13} & 952\spd{2.73} & 2313\spd{1.91} & 3280\spd{1.10} & 3552\spd{0.97} \\
 & PAN-SD $n{=}2$ & 50.0 & 5.96 & 221\spd{2.47} & 767\spd{2.20} & 2212\spd{1.83} & 3447\spd{1.16} & 3687\spd{1.00} \\
 & PAN-SD $n{=}3$ & 55.5 & 6.51 & 189\spd{2.11} & 667\spd{1.91} & 1977\spd{1.63} & 3390\spd{1.14} & 3644\spd{0.99} \\
 & N-gram $n{=}1$ & 31.8 & 4.18 & 261\spd{2.92} & 897\spd{2.57} & 2149\spd{1.77} & 3016\spd{1.02} & 3270\spd{0.89} \\
 & N-gram $n{=}2$ & 46.2 & 5.61 & 220\spd{2.46} & 770\spd{2.21} & 2189\spd{1.81} & 3417\spd{1.15} & 3647\spd{0.99} \\
 & N-gram $n{=}3$ & 53.1 & 6.31 & 186\spd{2.08} & 661\spd{1.89} & 1953\spd{1.61} & 3359\spd{1.13} & 3641\spd{0.99} \\
 & AD & 45.4 & 5.52 & 240\spd{2.68} & 832\spd{2.39} & 2305\spd{1.90} & 3445\spd{1.16} & 3668\spd{1.00} \\
 & standard SD & 66.2 & 7.62 & 50\spd{0.56} & 183\spd{0.52} & 694\spd{0.57} & 2000\spd{0.67} & 2728\spd{0.74} \\
\midrule
\multirow{8}{*}{20} & PAN-SD $n{=}1$ & 22.9 & 5.46 & 298\spd{3.33} & \textbf{980}\spd{2.81} & 2097\spd{1.73} & 2663\spd{0.90} & 2796\spd{0.76} \\
 & PAN-SD $n{=}2$ & 32.6 & 7.33 & 231\spd{2.58} & 814\spd{2.33} & 2112\spd{1.74} & 2984\spd{1.00} & 3199\spd{0.87} \\
 & PAN-SD $n{=}3$ & 37.4 & 8.25 & 193\spd{2.15} & 687\spd{1.97} & 1968\spd{1.63} & 3032\spd{1.02} & 3229\spd{0.88} \\
 & N-gram $n{=}1$ & 18.7 & 4.72 & 274\spd{3.06} & 886\spd{2.54} & 1806\spd{1.49} & 2309\spd{0.78} & 2411\spd{0.66} \\
 & N-gram $n{=}2$ & 29.0 & 6.77 & 229\spd{2.56} & 795\spd{2.28} & 2015\spd{1.66} & 2855\spd{0.96} & 3078\spd{0.84} \\
 & N-gram $n{=}3$ & 34.6 & 7.91 & 191\spd{2.13} & 677\spd{1.94} & 1910\spd{1.58} & 2974\spd{1.00} & 3216\spd{0.88} \\
 & AD & 29.0 & 6.62 & 252\spd{2.82} & 864\spd{2.48} & 2087\spd{1.72} & 2880\spd{0.97} & 3094\spd{0.84} \\
 & standard SD & 47.9 & 10.59 & 35\spd{0.39} & 126\spd{0.36} & 489\spd{0.40} & 1386\spd{0.47} & 1902\spd{0.52} \\
\midrule
\multirow{8}{*}{30} & PAN-SD $n{=}1$ & 16.5 & 5.69 & \textbf{307}\spd{3.43} & 960\spd{2.75} & 1767\spd{1.46} & 2205\spd{0.74} & 2271\spd{0.62} \\
 & PAN-SD $n{=}2$ & 24.0 & 7.80 & 237\spd{2.65} & 798\spd{2.29} & 1929\spd{1.59} & 2625\spd{0.88} & 2827\spd{0.77} \\
 & PAN-SD $n{=}3$ & 27.8 & 8.88 & 195\spd{2.17} & 684\spd{1.96} & 1847\spd{1.52} & 2778\spd{0.94} & 2967\spd{0.81} \\
 & N-gram $n{=}1$ & 13.1 & 4.89 & 280\spd{3.13} & 863\spd{2.47} & 1522\spd{1.26} & 1905\spd{0.64} & 1965\spd{0.54} \\
 & N-gram $n{=}2$ & 20.8 & 7.17 & 233\spd{2.60} & 777\spd{2.23} & 1821\spd{1.50} & 2464\spd{0.83} & 2631\spd{0.72} \\
 & N-gram $n{=}3$ & 25.1 & 8.49 & 195\spd{2.18} & 680\spd{1.95} & 1807\spd{1.49} & 2609\spd{0.88} & 2815\spd{0.77} \\
 & AD & 21.2 & 7.00 & 257\spd{2.87} & 850\spd{2.44} & 1899\spd{1.57} & 2481\spd{0.84} & 2637\spd{0.72} \\
 & standard SD & 36.8 & 12.04 & 26\spd{0.29} & 94\spd{0.27} & 356\spd{0.29} & 1018\spd{0.34} & 1403\spd{0.38} \\
\bottomrule
\end{tabular}
\caption{Qwen3-8B, Falko-MERLIN. Each SD cell: output throughput (tok/s, mean over 2 runs, per-cell std $<1.5\%$) with speedup vs.\ the autoregressive baseline at the same batch size; best per column (over all setups and $k$) in \textbf{bold}. Acceptance rate/length are batch-invariant and reported once per setup.}
\label{tab:raw-qwen3_8b-falko_merlin}
\end{table*}

\begin{table*}[t]
\centering\footnotesize
\setlength{\tabcolsep}{4pt}
\newcommand{\spd}[1]{\,{\scriptsize(#1$\times$)}}
\begin{tabular}{@{}ll rr rrrrr@{}}
\toprule
 & & \multicolumn{2}{c}{Acceptance} & \multicolumn{5}{c}{Output throughput tok/s (speedup vs.\ Autoregressive) at batch size} \\
\cmidrule(lr){3-4}\cmidrule(lr){5-9}
$k$ & Setup & Rate\,\% & Length &1 & 4 & 16 & 64 & 128 \\
\midrule
-- & Autoregressive & -- & -- & 52 & 196 & 656 & 1473 & 2002 \\
\midrule
\multirow{7}{*}{5} & PAN-SD $n{=}1$ & 67.2 & 4.36 & 182\spd{3.53} & 595\spd{3.04} & 1641\spd{2.50} & \textbf{2718}\spd{1.85} & 2968\spd{1.48} \\
 & PAN-SD $n{=}2$ & 77.8 & 4.89 & 156\spd{3.02} & 513\spd{2.62} & 1472\spd{2.24} & 2682\spd{1.82} & 3001\spd{1.50} \\
 & PAN-SD $n{=}3$ & 81.3 & 5.06 & 137\spd{2.66} & 452\spd{2.31} & 1346\spd{2.05} & 2631\spd{1.79} & 2991\spd{1.49} \\
 & N-gram $n{=}1$ & 60.4 & 4.02 & 170\spd{3.29} & 559\spd{2.85} & 1541\spd{2.35} & 2613\spd{1.77} & 2863\spd{1.43} \\
 & N-gram $n{=}2$ & 75.0 & 4.75 & 154\spd{2.98} & 501\spd{2.56} & 1418\spd{2.16} & 2633\spd{1.79} & 2992\spd{1.49} \\
 & N-gram $n{=}3$ & 79.9 & 5.00 & 137\spd{2.65} & 456\spd{2.33} & 1335\spd{2.04} & 2605\spd{1.77} & 2968\spd{1.48} \\
 & AD & 75.8 & 4.79 & 163\spd{3.16} & 532\spd{2.72} & 1518\spd{2.31} & 2664\spd{1.81} & \textbf{3005}\spd{1.50} \\
\midrule
\multirow{7}{*}{10} & PAN-SD $n{=}1$ & 52.0 & 6.16 & 238\spd{4.61} & 719\spd{3.67} & \textbf{1757}\spd{2.68} & 2570\spd{1.74} & 2777\spd{1.39} \\
 & PAN-SD $n{=}2$ & 64.4 & 7.38 & 195\spd{3.77} & 612\spd{3.12} & 1677\spd{2.56} & 2694\spd{1.83} & 2962\spd{1.48} \\
 & PAN-SD $n{=}3$ & 68.9 & 7.83 & 163\spd{3.16} & 536\spd{2.74} & 1493\spd{2.28} & 2597\spd{1.76} & 2890\spd{1.44} \\
 & N-gram $n{=}1$ & 44.4 & 5.44 & 216\spd{4.19} & 647\spd{3.30} & 1582\spd{2.41} & 2349\spd{1.60} & 2541\spd{1.27} \\
 & N-gram $n{=}2$ & 60.4 & 7.04 & 189\spd{3.67} & 592\spd{3.02} & 1609\spd{2.45} & 2587\spd{1.76} & 2857\spd{1.43} \\
 & N-gram $n{=}3$ & 66.7 & 7.67 & 162\spd{3.13} & 520\spd{2.66} & 1470\spd{2.24} & 2550\spd{1.73} & 2864\spd{1.43} \\
 & AD & 61.8 & 7.13 & 204\spd{3.96} & 642\spd{3.28} & 1721\spd{2.62} & 2665\spd{1.81} & 2915\spd{1.46} \\
\midrule
\multirow{7}{*}{20} & PAN-SD $n{=}1$ & 35.5 & 7.86 & 264\spd{5.12} & 784\spd{4.00} & 1634\spd{2.49} & 2126\spd{1.44} & 2239\spd{1.12} \\
 & PAN-SD $n{=}2$ & 47.3 & 10.14 & 206\spd{3.99} & 647\spd{3.30} & 1643\spd{2.51} & 2440\spd{1.66} & 2609\spd{1.30} \\
 & PAN-SD $n{=}3$ & 52.4 & 11.11 & 167\spd{3.24} & 546\spd{2.79} & 1509\spd{2.30} & 2400\spd{1.63} & 2613\spd{1.31} \\
 & N-gram $n{=}1$ & 28.5 & 6.69 & 238\spd{4.61} & 713\spd{3.64} & 1457\spd{2.22} & 1898\spd{1.29} & 1991\spd{0.99} \\
 & N-gram $n{=}2$ & 42.5 & 9.48 & 204\spd{3.94} & 636\spd{3.24} & 1608\spd{2.45} & 2321\spd{1.58} & 2488\spd{1.24} \\
 & N-gram $n{=}3$ & 48.9 & 10.77 & 168\spd{3.26} & 544\spd{2.78} & 1516\spd{2.31} & 2395\spd{1.63} & 2603\spd{1.30} \\
 & AD & 44.8 & 9.65 & 221\spd{4.29} & 676\spd{3.45} & 1663\spd{2.53} & 2379\spd{1.61} & 2567\spd{1.28} \\
\midrule
\multirow{7}{*}{30} & PAN-SD $n{=}1$ & 26.9 & 8.59 & \textbf{282}\spd{5.47} & \textbf{810}\spd{4.14} & 1485\spd{2.26} & 1857\spd{1.26} & 1910\spd{0.95} \\
 & PAN-SD $n{=}2$ & 37.1 & 11.48 & 215\spd{4.17} & 667\spd{3.40} & 1575\spd{2.40} & 2201\spd{1.49} & 2320\spd{1.16} \\
 & PAN-SD $n{=}3$ & 41.8 & 12.78 & 173\spd{3.36} & 555\spd{2.83} & 1439\spd{2.19} & 2202\spd{1.50} & 2373\spd{1.19} \\
 & N-gram $n{=}1$ & 20.8 & 7.20 & 248\spd{4.81} & 707\spd{3.61} & 1228\spd{1.87} & 1549\spd{1.05} & 1598\spd{0.80} \\
 & N-gram $n{=}2$ & 32.2 & 10.61 & 211\spd{4.09} & 644\spd{3.29} & 1465\spd{2.23} & 1998\spd{1.36} & 2132\spd{1.07} \\
 & N-gram $n{=}3$ & 37.9 & 12.32 & 174\spd{3.37} & 554\spd{2.83} & 1412\spd{2.15} & 2138\spd{1.45} & 2299\spd{1.15} \\
 & AD & 34.9 & 10.83 & 229\spd{4.43} & 688\spd{3.51} & 1554\spd{2.37} & 2113\spd{1.43} & 2245\spd{1.12} \\
\bottomrule
\end{tabular}
\caption{Gemma4-12B, Write \& Improve 2024. Each SD cell: output throughput (tok/s, mean over 2 runs, per-cell std $<1\%$) with speedup vs.\ the autoregressive baseline at the same batch size; best per column (over all setups and $k$) in \textbf{bold}. Acceptance rate/length are batch-invariant and reported once per setup.}
\label{tab:raw-gemma4_12b-writeandimprove2024}
\end{table*}

\begin{table*}[t]
\centering\footnotesize
\setlength{\tabcolsep}{4pt}
\newcommand{\spd}[1]{\,{\scriptsize(#1$\times$)}}
\begin{tabular}{@{}ll rr rrrrr@{}}
\toprule
 & & \multicolumn{2}{c}{Acceptance} & \multicolumn{5}{c}{Output throughput tok/s (speedup vs.\ Autoregressive) at batch size} \\
\cmidrule(lr){3-4}\cmidrule(lr){5-9}
$k$ & Setup & Rate\,\% & Length &1 & 4 & 16 & 64 & 128 \\
\midrule
-- & Autoregressive & -- & -- & 90 & 351 & 1244 & 3048 & 3747 \\
\midrule
\multirow{8}{*}{5} & PAN-SD $n{=}1$ & 68.6 & 4.43 & 312\spd{3.48} & 1082\spd{3.08} & 2912\spd{2.34} & 4309\spd{1.41} & 4690\spd{1.25} \\
 & PAN-SD $n{=}2$ & 79.0 & 4.95 & 266\spd{2.97} & 930\spd{2.65} & 2673\spd{2.15} & 4297\spd{1.41} & \textbf{4704}\spd{1.26} \\
 & PAN-SD $n{=}3$ & 82.7 & 5.13 & 233\spd{2.60} & 828\spd{2.35} & 2479\spd{1.99} & 4153\spd{1.36} & 4550\spd{1.21} \\
 & N-gram $n{=}1$ & 62.1 & 4.10 & 291\spd{3.25} & 1016\spd{2.89} & 2727\spd{2.19} & 4086\spd{1.34} & 4483\spd{1.20} \\
 & N-gram $n{=}2$ & 76.4 & 4.82 & 264\spd{2.95} & 923\spd{2.63} & 2634\spd{2.12} & 4184\spd{1.37} & 4595\spd{1.23} \\
 & N-gram $n{=}3$ & 81.4 & 5.07 & 232\spd{2.59} & 821\spd{2.34} & 2453\spd{1.97} & 4148\spd{1.36} & 4493\spd{1.20} \\
 & AD & 77.1 & 4.85 & 275\spd{3.08} & 952\spd{2.71} & 2673\spd{2.15} & 4133\spd{1.36} & 4572\spd{1.22} \\
 & standard SD & 88.5 & 5.43 & 70\spd{0.78} & 260\spd{0.74} & 992\spd{0.80} & 2888\spd{0.95} & 3669\spd{0.98} \\
\midrule
\multirow{8}{*}{10} & PAN-SD $n{=}1$ & 53.7 & 6.33 & 412\spd{4.61} & 1385\spd{3.94} & 3064\spd{2.46} & 4174\spd{1.37} & 4517\spd{1.21} \\
 & PAN-SD $n{=}2$ & 66.2 & 7.56 & 330\spd{3.69} & 1139\spd{3.24} & 2959\spd{2.38} & 4228\spd{1.39} & 4617\spd{1.23} \\
 & PAN-SD $n{=}3$ & 71.0 & 8.04 & 279\spd{3.12} & 976\spd{2.78} & 2701\spd{2.17} & 4171\spd{1.37} & 4583\spd{1.22} \\
 & N-gram $n{=}1$ & 46.3 & 5.63 & 379\spd{4.23} & 1291\spd{3.67} & 2852\spd{2.29} & 3870\spd{1.27} & 4214\spd{1.12} \\
 & N-gram $n{=}2$ & 62.3 & 7.22 & 327\spd{3.65} & 1115\spd{3.17} & 2946\spd{2.37} & 4226\spd{1.39} & 4587\spd{1.22} \\
 & N-gram $n{=}3$ & 68.8 & 7.88 & 275\spd{3.07} & 967\spd{2.75} & 2701\spd{2.17} & 4153\spd{1.36} & 4579\spd{1.22} \\
 & AD & 63.7 & 7.32 & 350\spd{3.91} & 1199\spd{3.41} & \textbf{3082}\spd{2.48} & \textbf{4317}\spd{1.42} & 4690\spd{1.25} \\
 & standard SD & 79.5 & 8.95 & 58\spd{0.65} & 210\spd{0.60} & 800\spd{0.64} & 2309\spd{0.76} & 3138\spd{0.84} \\
\midrule
\multirow{8}{*}{20} & PAN-SD $n{=}1$ & 37.1 & 8.16 & 477\spd{5.33} & 1532\spd{4.36} & 2929\spd{2.36} & 3712\spd{1.22} & 3868\spd{1.03} \\
 & PAN-SD $n{=}2$ & 49.2 & 10.52 & 372\spd{4.15} & 1277\spd{3.63} & 2956\spd{2.38} & 3949\spd{1.30} & 4224\spd{1.13} \\
 & PAN-SD $n{=}3$ & 54.5 & 11.53 & 303\spd{3.38} & 1071\spd{3.05} & 2779\spd{2.23} & 3904\spd{1.28} & 4245\spd{1.13} \\
 & N-gram $n{=}1$ & 30.1 & 7.00 & 432\spd{4.83} & 1354\spd{3.85} & 2486\spd{2.00} & 3194\spd{1.05} & 3340\spd{0.89} \\
 & N-gram $n{=}2$ & 44.4 & 9.86 & 368\spd{4.11} & 1235\spd{3.51} & 2822\spd{2.27} & 3799\spd{1.25} & 4091\spd{1.09} \\
 & N-gram $n{=}3$ & 51.1 & 11.21 & 301\spd{3.36} & 1058\spd{3.01} & 2717\spd{2.18} & 3877\spd{1.27} & 4224\spd{1.13} \\
 & AD & 46.6 & 10.01 & 397\spd{4.44} & 1332\spd{3.79} & 2963\spd{2.38} & 3952\spd{1.30} & 4239\spd{1.13} \\
 & standard SD & 65.0 & 14.00 & 45\spd{0.50} & 159\spd{0.45} & 608\spd{0.49} & 1717\spd{0.56} & 2488\spd{0.66} \\
\midrule
\multirow{8}{*}{30} & PAN-SD $n{=}1$ & 28.3 & 8.96 & \textbf{517}\spd{5.78} & \textbf{1554}\spd{4.42} & 2571\spd{2.07} & 3143\spd{1.03} & 3250\spd{0.87} \\
 & PAN-SD $n{=}2$ & 38.9 & 11.97 & 393\spd{4.39} & 1282\spd{3.65} & 2758\spd{2.22} & 3642\spd{1.19} & 3871\spd{1.03} \\
 & PAN-SD $n{=}3$ & 44.0 & 13.37 & 315\spd{3.52} & 1081\spd{3.08} & 2666\spd{2.14} & 3685\spd{1.21} & 3978\spd{1.06} \\
 & N-gram $n{=}1$ & 22.0 & 7.57 & 460\spd{5.13} & 1374\spd{3.91} & 2190\spd{1.76} & 2706\spd{0.89} & 2792\spd{0.75} \\
 & N-gram $n{=}2$ & 33.9 & 11.10 & 383\spd{4.28} & 1241\spd{3.53} & 2628\spd{2.11} & 3424\spd{1.12} & 3605\spd{0.96} \\
 & N-gram $n{=}3$ & 39.9 & 12.94 & 313\spd{3.50} & 1069\spd{3.04} & 2558\spd{2.06} & 3466\spd{1.14} & 3739\spd{1.00} \\
 & AD & 36.5 & 11.29 & 418\spd{4.68} & 1345\spd{3.83} & 2768\spd{2.23} & 3582\spd{1.17} & 3777\spd{1.01} \\
 & standard SD & 54.1 & 17.22 & 35\spd{0.40} & 123\spd{0.35} & 470\spd{0.38} & 1374\spd{0.45} & 2006\spd{0.54} \\
\bottomrule
\end{tabular}
\caption{Qwen3-8B, Write \& Improve 2024. Each SD cell: output throughput (tok/s, mean over 2 runs, per-cell std $<1.5\%$) with speedup vs.\ the autoregressive baseline at the same batch size; best per column (over all setups and $k$) in \textbf{bold}. Acceptance rate/length are batch-invariant and reported once per setup.}
\label{tab:raw-qwen3_8b-writeandimprove2024}
\end{table*}

\end{document}